%% file: ms.tex
\newcommand{\extendednote}{\par\textbf{Extended version} --- This version of
  the AAAI 2027 paper includes the supplementary material as an appendix.}

\AddToHook{begindocument/before}{\nocopyright}

\AddToHook{begindocument/before}{\usepackage{pdfpages}}
\AddToHook{enddocument}{\includepdf[pages=-]{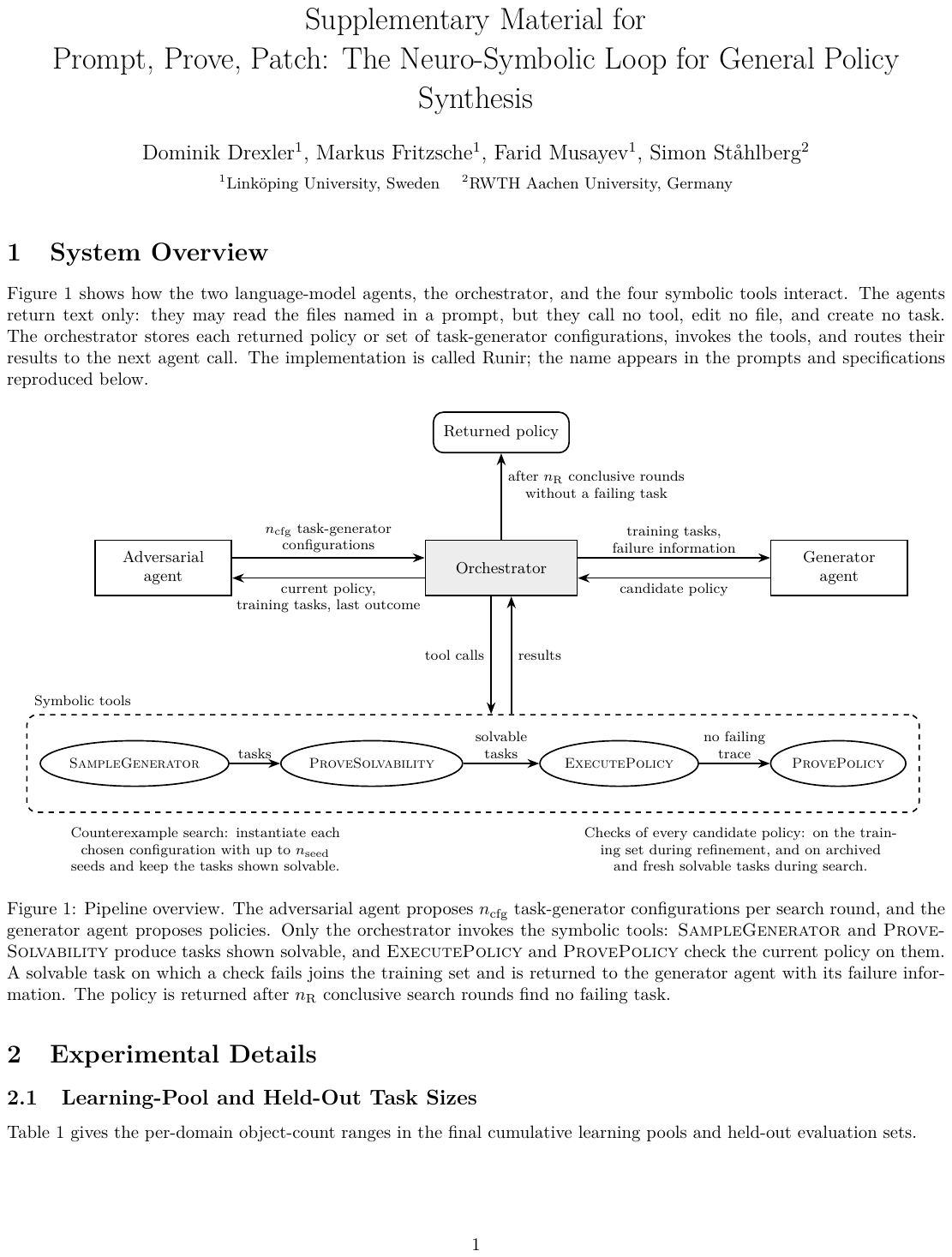}}

\documentclass[letterpaper]{article} 
\usepackage{aaai2027}  
\usepackage[hyphens]{url}  
\usepackage{graphicx} 
\usepackage{natbib}  
\usepackage{caption} 
\pdftrailerid{}
\usepackage{booktabs}
\usepackage{amsmath,amsfonts}
\usepackage{xspace}
\usepackage{multirow}
\usepackage{microtype}

\title{Prompt, Prove, Patch: The Neuro-Symbolic Loop for General Policy Synthesis}

\author{
    Dominik Drexler\textsuperscript{\rm 1},
    Markus Fritzsche\textsuperscript{\rm 1},
    Farid Musayev\textsuperscript{\rm 1},
    Simon St{\aa}hlberg\textsuperscript{\rm 2}
}
\affiliations{
    \textsuperscript{\rm 1}Link{\"o}ping University, Sweden\\
    \textsuperscript{\rm 2}RWTH Aachen University, Germany\\
    dominik.drexler@liu.se,
    markus.fritzsche@liu.se,
    farid.musayev@liu.se,
    simon.stahlberg@gmail.com
}

\input{commands}

\begin{document}

\maketitle

\input{abstract.tex}
\input{introduction.tex}
\input{related_work.tex}
\input{background.tex}
\input{learning.tex}
\input{experiments.tex}
\input{conclusions.tex}
\input{acknowledgements.tex}

\bibliography{abbrv,literatur,extra,crossref}


\end{document}

%% file: commands.tex
\newcommand{\defined}[1]{\emph{#1}}

\newcommand{\inlinecite}[1]{\citet{#1}}
\newcommand{\tup}[1]{\ensuremath{\langle #1 \rangle}}

\newcommand{\naturals}{\ensuremath{\mathbb{N}}}
\newcommand{\features}{\ensuremath{\Phi}}
\newcommand{\Concept}{\ensuremath{C}}
\newcommand{\Role}{\ensuremath{R}}
\newcommand{\Boolean}{\ensuremath{B}}
\newcommand{\Numerical}{\ensuremath{N}}
\newcommand{\ctwologic}{\ensuremath{C_2}}
\newcommand{\policy}{\ensuremath{\pi}}
\newcommand{\parameter}{\ensuremath{\theta}}
\newcommand{\parameterspace}{\ensuremath{\Theta}}
\newcommand{\taskgenerator}{\ensuremath{\gamma}}
\newcommand{\hFF}{\ensuremath{h_{\mathrm{FF}}}}
\newcommand{\relstructure}{\ensuremath{\mathcal{I}}}
\newcommand{\universe}{\ensuremath{\Delta}}
\newcommand{\task}{\ensuremath{\tau}\xspace}
\newcommand{\domain}{\ensuremath{\mathcal{D}}}
\newcommand{\problemclass}{\ensuremath{\mathcal{Q}}}
\newcommand{\statemodel}{\ensuremath{\mathcal{S}}}
\newcommand{\policygraph}{\ensuremath{\mathcal{H}}}
\newcommand{\policypath}{\ensuremath{\rho}}
\newcommand{\policypaths}{\ensuremath{\mathcal{R}}}
\newcommand{\pathsuccess}[1]{\ensuremath{\operatorname{success}(#1)}}
\newcommand{\states}{\ensuremath{S}}
\newcommand{\transitions}{\ensuremath{T}}

\newcommand{\goalstatesof}[1]{\ensuremath{\states_{\goal,#1}}}

\newcommand{\predicates}{\ensuremath{\mathcal{P}}}
\newcommand{\predicate}{\ensuremath{P}}
\newcommand{\atomic}{\ensuremath{A}}

\newcommand{\groundatoms}{\ensuremath{\overline{\predicate}}}

\newcommand{\actionschemas}{\ensuremath{\mathcal{A}}}

\newcommand{\groundaction}{\ensuremath{\overline{a}}}
\newcommand{\objects}{\ensuremath{\mathcal{O}}}
\newcommand{\object}{\ensuremath{o}}

\newcommand{\state}{\ensuremath{s}}
\newcommand{\initialstate}{\ensuremath{I}}
\newcommand{\goal}{\ensuremath{\mathcal{G}}}

\newcommand{\peffect}[1]{\ensuremath{\mathit{eff}^+(#1)}}
\newcommand{\meffect}[1]{\ensuremath{\mathit{eff}^-(#1)}}

\newcommand{\pplus}{\raisebox{.15ex}{\footnotesize$\uparrow$}}
\newcommand{\mminus}{\raisebox{.15ex}{\footnotesize$\downarrow$}}

\newcommand{\EQ}[1]{#1{\,=\,}0}
\newcommand{\GT}[1]{#1{\,>\,}0}

\newcommand{\DEC}[1]{#1\mminus}
\newcommand{\INC}[1]{#1\pplus}
\newcommand{\UNK}[1]{#1{\,?}}
\newcommand{\REM}[1]{#1{\,=}}

\newcommand{\prule}[2]{\{ #1 \} \mapsto \{ #2 \}}

\newcommand{\nfail}{\ensuremath{n_{\mathrm{fail}}}}
\newcommand{\ngen}{\ensuremath{n_{\mathrm{GEN}}}}
\newcommand{\nadv}{\ensuremath{n_{\mathrm{ADV}}}}
\newcommand{\nbatch}{\ensuremath{n_{\mathrm{cfg}}}}
\newcommand{\nseed}{\ensuremath{n_{\mathrm{seed}}}}
\newcommand{\nround}{\ensuremath{n_{\mathrm{R}}}}

\newcommand{\colDomain}{\ensuremath{\text{Domain}}}
\newcommand{\colG}{\ensuremath{\text{GEN}}}
\newcommand{\colA}{\ensuremath{\text{ADV}}}
\newcommand{\colTag}{\ensuremath{\text{T}_{\text{LM}}}}
\newcommand{\colTnon}{\ensuremath{\text{T}_{\text{tools}}}}
\newcommand{\colFB}{\ensuremath{\text{B}}}
\newcommand{\colFN}{\ensuremath{\text{N}}}
\newcommand{\colCmax}{\ensuremath{\text{C}_{\text{m}}}}
\newcommand{\colCsum}{\ensuremath{\text{C}_{\text{s}}}}
\newcommand{\colR}{\ensuremath{\text{R}}}
\newcommand{\colPv}{\ensuremath{\text{Ver.}}}
\newcommand{\colEx}{\ensuremath{\text{Exec.}}}

\newcommand{\lama}{\ensuremath{\text{LAMA}}\xspace}
\newcommand{\bfws}{\ensuremath{\text{BFWS}}\xspace}
\newcommand{\numtasks}[1]{\small{(#1)}}

\providecommand{\extendednote}{}

%% file: abstract.tex
\begin{abstract}
Generalized planning seeks a general policy that solves every solvable task in a
problem class. Existing learning methods typically assume a fixed set of
training tasks. Constructing this set by hand can be time-consuming because it
must expose the range of situations relevant to a general policy.
We present a counterexample-guided method that adaptively constructs the training set using a generator agent and an adversarial agent.
For each domain, a parameterized task generator defines the space of tasks
considered. The generator agent proposes task-independent policies expressed as
rules over description-logic features, while the adversarial
agent searches generator parameters and random seeds for solvable tasks on
which the current policy fails. Symbolic planning and verification tools
confirm solvability and policy failure before adding a task to the training set.
Policy evaluation uses an execution check followed by exhaustive exploration of the policy-induced state space.
Failures are returned as unhandled states or non-goal cycles and used to revise the policy.
Synthesis terminates when bounded counterexample search finds no additional
solvable task on which the policy fails, providing an explicit stopping
condition but not a proof over the full problem class.
Across fifteen classical planning domains, the learned policies use relational features beyond the reach of practical bounded feature enumeration.
Exhaustive verification proves that the policy solves every training task for
which verification terminates; the remaining cases are reported as
resource-limited. The policies execute successfully on all 1,500 larger
held-out tasks.
\end{abstract}

\begin{links}
\link{Code and data}{https://doi.org/10.5281/zenodo.24788781}
\extendednote
\end{links}

%% file: introduction.tex
\section{Introduction}

Generalized planning seeks a single policy that solves every
solvable task in a problem class. The tasks share a domain description but may
contain different objects and grow without a size bound. A general
policy therefore cannot refer to particular objects or enumerate
task-specific states. Instead, it must act on task-independent state properties,
such as whether a package is in the wrong city or a vehicle is co-located with it.
Learning such a policy also depends on the tasks used during synthesis.
The training set must expose the distinctions needed by a correct policy,
yet it is unclear in advance which tasks do so. Constructing it by hand can
therefore be time-consuming.

The closest generalized planning methods learn rule-based policies by selecting
description-logic features from a pre-enumerated pool on a fixed training set
\cite{bonet-geffner-ijcai2018,frances-et-al-aaai2021}. Recent LLM-based work
generates relational abstractions for generalized planning
\cite{cui-et-al-arxiv2026}, while domain-independent task-generation methods
construct legal planning tasks \cite{grundke-et-al-kr2025}. These lines leave
open how to combine feature generation and symbolic verification with adaptive
selection of training tasks guided by the current policy.

We replace manually created training tasks with a counterexample-guided loop between
persistent generator and adversarial agents. A deterministic orchestrator maintains both sessions, transfers their
outputs, and alone invokes symbolic tools under fixed resource limits. The
adversarial agent searches task-generator parameters and seeds;
a task joins the training set only after a planner finds a plan and policy
evaluation confirms failure. For revision, the generator agent receives
the failing task and either a trace to an unhandled non-goal state with its
immediate successors and a satisficing plan from that state,
or a trace prefix to a non-goal cycle. A candidate that
passes the training set returns to counterexample search. Synthesis accepts it
when bounded search finds no further solvable failing task. This stopping
condition does not prove correctness over the full problem class. After
synthesis, we evaluate the policy on held-out tasks with strictly more objects
than any training task and thus expected to be harder.

The generator agent proposes policies as rules over task-independent
description-logic features. For each training task, the orchestrator performs
one randomized policy execution and then exhaustively explores the reachable
policy-induced state space. Successful exhaustive exploration verifies the
policy on that task; an unhandled state or non-goal cycle triggers revision,
while a resource limit is inconclusive.

We formalize the policy language and four symbolic tools, grounding iterative
language-model proposals \cite{yao-et-al-neurips2023,yao-et-al-iclr2023} in
general policy synthesis. Across fifteen domains, the policies execute
successfully on all 1,500 larger held-out tasks. Feature generation yields policies
beyond practical bounded feature enumeration; we analyze four policies.

%% file: related_work.tex
\section{Related Work}

\paragraph{Relational Policy Representations.}
We build on general policies represented as rules over relational state
features. Description-logic concepts and roles were introduced as a feature
language for generalized policies
\cite{martin-geffner-ai2004}, then developed into feature pools and
rule-based general policies with denotation independent of
any task's objects
\cite{bonet-geffner-ijcai2018,bonet-et-al-aaai2019,frances-et-al-aaai2021,bonet-geffner-aaai2021};
sketches extend this by decomposing tasks into bounded-width subtasks \cite{drexler-et-al-icaps2022,drexler-et-al-jair2024}. We inherit
and extend this language and policy form.

\paragraph{Learning General Policies.}
General policies have also been learned in other representations
\cite{srivastava-et-al-aij2011,hu-degiacomo-ijcai2011}. Program-synthesis
methods search for imperative programs over the training tasks
\cite{segovia-et-al-aij2019,segovia-et-al-icaps2021}, and deep learning trains
neural policies that generalize across task sizes, including
action-schema networks \cite{toyer-et-al-aaai2018,toyer-et-al-jair2020},
transferable policies for relational domains \cite{garg-et-al-icaps2019}, deep
reinforcement learning \cite{rivlin-et-al-icaps2020wsprl}, and graph neural
networks
\cite{stahlberg-et-al-icaps2022,stahlberg-et-al-kr2022,stahlberg-et-al-kr2023}.
These methods fix the policy representation---expert-supplied or
pre-enumerated features \cite{degraaff-et-al-icaps2021wskeps}, a program
grammar, or a network---before search, and do not generate counterexample tasks
to guide revisions. Our method fixes the description-logic grammar but not a
finite feature pool: the generator agent incrementally proposes features
and rules, while counterexample search expands the training set.

\paragraph{Language Models and Planning.}
Language models have been used to generate plans or domain-general
programs \cite{huang-et-al-arxiv2022,silver-et-al-aaai2024}, including Python
programs that operate over PDDL domains while invoking planning machinery
\cite{silver-et-al-aaai2024}. Other planner-in-the-loop approaches include
LLM+P, which translates a task into PDDL for a planner
\cite{liu-et-al-arxiv2023}, and LLM-Modulo frameworks, which pair a
language-model generator with external validators of its proposals
\cite{kambhampati-et-al-icml2024}. These systems generate a per-task plan or
model, or an imperative program around a planning system. Our generator agent
instead proposes a general policy over relational features with semantics
for every task. Recent LLM-based work also generates relational abstractions
for generalized planning \cite{cui-et-al-arxiv2026}. As in our method, its
feature expressions contain no task-specific object names and are thus
invariant under object renaming. Our generator agent additionally
revises features and rules from concrete failure information.

\paragraph{Counterexample Synthesis.}
Counterexample-guided inductive synthesis searches a fixed grammar, querying a
verification oracle for inputs on which a candidate fails
\cite{solar-lezama-et-al-asplos2006}; counterexample-guided abstraction
refinement applies it in model checking and in abstraction heuristics for
classical planning
\cite{clarke-et-al-cav2000,seipp-helmert-icaps2013,seipp-helmert-jair2018}.
Formal legality constraints can make a task class explicit and support
domain-independent task generation \cite{grundke-et-al-kr2025}. Our setting
assumes a parameterized generator for each domain, and an agent adaptively
selects configurations that challenge the current policy. A language model
rather than a constraint solver proposes candidate policies, following
iterative reasoning-and-acting methods
\cite{yao-et-al-iclr2023,yao-et-al-neurips2023}. The verification tools return
the failing task together with either a policy trace to a reachable unhandled
non-goal state and its immediate successors, or a policy-compatible trace
prefix leading to a reachable non-goal cycle. This information guides further
feature and rule proposals within the fixed grammar.

%% file: background.tex
\section{Background}

\subsection{Classical Planning}

A \defined{classical planning task} is a tuple
$\task=\tup{\predicates,\actionschemas,\objects,\initialstate,\goal}$, with
planning domain $\domain=\tup{\predicates,\actionschemas}$. Predicates have
fixed arities; atoms, literals, and actions without variables are
\defined{ground}. A state $\state$ is represented by the set
$\groundatoms(\state)$ of ground atoms true in it, with all others false, and
$\goal$ is a set of ground literals. A ground action $\groundaction$ is
applicable when its precondition literals hold; its positive and negative
effects yield the successor $\state'$ with
$\groundatoms(\state')=(\groundatoms(\state)\setminus
\meffect{\groundaction})\cup\peffect{\groundaction}$. A \defined{plan} is an
applicable action sequence from $\initialstate$ to a state satisfying $\goal$.

The \defined{state-transition system} of \task is
$\statemodel(\task)=\tup{\states_\task,\transitions_\task,\initialstate_\task,\goalstatesof{\task}}$.
Here $\states_\task$ is the set of states reachable from $\initialstate_\task$ by applying
ground actions, $\transitions_\task\subseteq \states_\task\times \states_\task$ contains
$(\state,\state')$ iff some applicable ground action maps $\state$ to
$\state'$, and $\goalstatesof{\task}\subseteq \states_\task$ is the set of reachable
states satisfying $\goal$. A \defined{path} in $\statemodel(\task)$ is
either a finite sequence $\state_0,\ldots,\state_k$ with
$(\state_i,\state_{i+1})\in\transitions_\task$ for all $0\leq i<k$, or an infinite
sequence $\state_0,\state_1,\ldots$ with
$(\state_i,\state_{i+1})\in\transitions_\task$ for all $i\in\naturals$.
Policy paths stop at their first goal state. Otherwise, a path is
\defined{maximal} if it is infinite, or finite with no outgoing edge from its
last state in $\transitions_\task$. A \defined{cycle} is a
path $\state_0,\ldots,\state_k$ with $k>0$ and $\state_0=\state_k$.

\subsection{Description-Logic Features}

General policies use task-independent properties rather than task-specific
objects or sizes. We evaluate
\defined{features} over the relational structure
$\relstructure_{\state,\goal}$ whose universe is $\universe=\objects$. State and
positive/negative goal predicates denote their tuples in $\state$ and $\goal$;
unary predicates induce concepts over $\universe$ and binary predicates induce
roles over $\universe\times\universe$ \cite{baader-et-al-2003}.

\paragraph{Syntax and Semantics.}
The feature grammar has concept and role terms,
combined into Boolean and numerical features;
a feature's \defined{complexity} is the number of grammar rules applied to
construct it.
Concept terms are defined by
\[
\begin{aligned}
\Concept ::= {} & \top\mid\bot\mid \atomic_\state\mid \atomic_\goal^+\mid \atomic_\goal^-\mid \neg \Concept\mid \Concept\sqcap \Concept'\mid \Concept\sqcup \Concept' \\
        & \mid \exists \Role.\Concept\mid \forall \Role.\Concept\mid {\ge}n \Role.\Concept\mid {\le}n \Role.\Concept\mid {=}n \Role.\Concept \\
        & \mid \Role\subseteq \Role'\mid \Role\doteq \Role'\mid \Role:\{i_1,\ldots,i_k\} \\
        & \mid \{i_1,\ldots,i_k\}.
\end{aligned}
\]
where $\atomic_\state$ is a state concept, $\atomic_\goal^+$ and $\atomic_\goal^-$ are positive and
negative goal concepts, and $i_1,\ldots,i_k$ are
individual names; $\{i_1,\ldots,i_k\}$ is a one-of concept, with nominals as
the singleton case (reserved for domain constants). The unqualified forms
${\ge}n\,\Role$, ${\le}n\,\Role$, and $=n\,\Role$ abbreviate the corresponding
restrictions with $\Concept=\top$.
Role terms are
\[
\begin{aligned}
\Role ::= {} & U\mid \predicate_\state\mid \predicate_\goal^+\mid \predicate_\goal^-\mid \neg \Role\mid \Role\sqcap \Role'\mid \Role\sqcup \Role'\mid \Role^{-1} \\
        & \mid \Role\circ \Role'\mid \Role^+\mid \Role^*\mid \Role|\Concept\mid \mathit{id}(\Concept).
\end{aligned}
\]
Writing $\relstructure=\relstructure_{\state,\goal}$, the grammar constructs are
interpreted as:
\begin{itemize}
        \itemsep=0pt
        \parsep=0pt
        \topsep=1pt

        \item $\top^{\relstructure}=\universe$ and $\bot^{\relstructure}=\emptyset$.
        For each unary predicate symbol $\atomic$, $\atomic_\state^{\relstructure}$ is the set of objects
        satisfying $\atomic$ in $\state$, while $(\atomic_\goal^+)^{\relstructure}$ and
        $(\atomic_\goal^-)^{\relstructure}$ are the sets of objects occurring in positive and
        negative goal literals over $\atomic$, respectively. For each binary predicate symbol
        $\predicate$, $\predicate_\state^{\relstructure}$ is the set of pairs satisfying $\predicate$ in $\state$, while
        $(\predicate_\goal^+)^{\relstructure}$ and $(\predicate_\goal^-)^{\relstructure}$ are the sets of pairs
        occurring in positive and negative goal literals over $\predicate$, respectively. Each
        individual name $i$ denotes an object $i^{\relstructure}\in\universe$.

        \item Boolean concept connectives are set operations:
        $(\neg \Concept)^{\relstructure}=\universe\setminus \Concept^{\relstructure}$,
        $(\Concept\sqcap \Concept')^{\relstructure}=\Concept^{\relstructure}\cap (\Concept')^{\relstructure}$, and
        $(\Concept\sqcup \Concept')^{\relstructure}=\Concept^{\relstructure}\cup (\Concept')^{\relstructure}$.

        \item Role quantifiers select objects by $\Role$-successors:
        $(\exists \Role.\Concept)^{\relstructure}=\{\object\mid \exists \object'.(\object,\object')\in \Role^{\relstructure},
        \object'\in \Concept^{\relstructure}\}$, and
        $(\forall \Role.\Concept)^{\relstructure}=\{\object\mid \forall \object'.(\object,\object')\in \Role^{\relstructure}
        \Rightarrow \object'\in \Concept^{\relstructure}\}$.

        \item Number restrictions count restricted successors:
        $({\ge}n \Role.\Concept)^{\relstructure}$, $({\le}n \Role.\Concept)^{\relstructure}$, and
        $(=n \Role.\Concept)^{\relstructure}$ contain objects $\object$ for which $|\{\object'\mid (\object,\object')\in \Role^{\relstructure},
        \object'\in \Concept^{\relstructure}\}|$ is at least, at most, or equal to $n$.

        \item Role comparisons used as concepts compare each object's sets of successors:
        $(\Role\subseteq \Role')^{\relstructure}=\{\object\mid \forall \object'.(\object,\object')\in \Role^{\relstructure}
        \Rightarrow (\object,\object')\in (\Role')^{\relstructure}\}$, and
        $(\Role\doteq \Role')^{\relstructure}=\{\object\mid \forall \object'.(\object,\object')\in \Role^{\relstructure}
        \Leftrightarrow (\object,\object')\in (\Role')^{\relstructure}\}$. Role fillers require all listed
        objects as successors:
        $(\Role:\{i_1,\ldots,i_k\})^{\relstructure}=\{\object\mid
        \{i_1^{\relstructure},\ldots,i_k^{\relstructure}\}\subseteq\{\object'\mid
        (\object,\object')\in \Role^{\relstructure}\}\}$. One-of concepts are interpreted as
        $\{i_1,\ldots,i_k\}^{\relstructure}=\{i_1^{\relstructure},\ldots,i_k^{\relstructure}\}$.

        \item Role constructors denote binary relations:
        $U^{\relstructure}=\universe\times\universe$,
        $(\neg \Role)^{\relstructure}=(\universe\times\universe)\setminus \Role^{\relstructure}$,
        $(\Role\sqcap \Role')^{\relstructure}=\Role^{\relstructure}\cap (\Role')^{\relstructure}$,
        $(\Role\sqcup \Role')^{\relstructure}=\Role^{\relstructure}\cup (\Role')^{\relstructure}$,
        $(\Role^{-1})^{\relstructure}=\{(\object',\object)\mid (\object,\object')\in \Role^{\relstructure}\}$, and $(\Role\circ \Role')^{\relstructure}=\{(\object,\object'')\mid \exists \object'.(\object,\object')\in
        \Role^{\relstructure},(\object',\object'')\in (\Role')^{\relstructure}\}$.

        \item $\Role^+$ and $\Role^*$ are the transitive and reflexive-transitive closures, respectively.
        For $n\in\naturals$, $(\Role^{\relstructure})^0=\{(\object,\object)\mid \object\in\universe\}$ and
        $(\Role^{\relstructure})^{n+1}=(\Role^{\relstructure})^n\circ \Role^{\relstructure}$.
        $(\Role|\Concept)^{\relstructure}=\{(\object,\object')\in \Role^{\relstructure}\mid \object'\in \Concept^{\relstructure}\}$,
        and $\mathit{id}(\Concept)^{\relstructure}=\{(\object,\object)\mid \object\in \Concept^{\relstructure}\}$.

        \item Boolean features are truth-valued: zero-arity state/goal tests,
        $\Concept\ne\emptyset$, and $\Role\ne\emptyset$, true exactly when the condition holds in
        $\relstructure$.

        \item Numerical features take values in $\naturals\cup\{\infty\}$: the
        cardinalities $|\Concept|$ and $|\Role|$, and the role distance
        $d_{\Role}(\Concept, \Concept')=\min\{n\mid (\Concept^{\relstructure}\times (\Concept')^{\relstructure})\cap
        (\Role^{\relstructure})^n\ne\emptyset\}$, with value $\infty$ if no such $n$ exists.

\end{itemize}

\paragraph{Example.}
In a Blocks state with $\mathit{on}_\state=\{(c,b),(b,a)\}$, transitive closure adds
$(c,a)$, capturing that $c$ is above $a$. If the goal requires $(a,b)$, then
$|\,\mathit{on}_\goal^+\sqcap\neg\,\mathit{on}_\state\,|=1$ counts this unsatisfied goal
atom and becomes $0$ when it is satisfied.

\paragraph{Expressivity.}
The description-logic feature languages used in prior generalized planning work
are closely related to \ctwologic{}, first-order logic with counting and at most
two variables, and inherit its expressive limitations~\cite{drexler-et-al-kr2024}.
The same bound applies to GNN-based policy
learners~\cite{stahlberg-et-al-kr2022,drexler-et-al-kr2024}; distinctions
outside \ctwologic{} thus lie beyond both pre-enumerated feature pools and GNN
policies.
Our grammar keeps the constructors of this standard, \ctwologic-bounded feature
language and adds two extensions beyond \ctwologic{}: role
composition and transitive closure. Role composition stays within first-order
logic but requires more than two variables, so it lies beyond \ctwologic{};
transitive closure is not first-order definable, and the distance
feature builds on it.\footnote{Unlike \inlinecite{frances-et-al-aaai2021}, we allow arbitrary source and target
  concepts in $d_{\Role}(\Concept, \Concept')$.} The grammar's remaining constructors, such as role
comparisons over \ctwologic-definable roles, stay within \ctwologic{}.
These constructors occur in the learned policies: the Logistics policy uses
role composition to represent whether a package or vehicle is in its
destination city, while transitive closure and distance features represent
reachability such as the \emph{above} relation in Blocks and shortest paths in
grid domains.

\subsection{Generalized Planning}

Generalized planning seeks a single general policy that solves every solvable
task in a problem class.

\paragraph{Problem Classes.} A \defined{problem class} $\problemclass$ over a
common domain $\domain$ is a set of tasks whose first two components are
$\domain$ and whose objects, initial state, and goal may vary.

\paragraph{General Policies.}
Let $\features=\features_{\Boolean}\cup\features_{\Numerical}$ be a finite set of Boolean features $\features_{\Boolean}$ and numerical
features $\features_{\Numerical}$. For a feature $f\in\features$ and a state $\state$, $f(\state)$
denotes the value of $f$ in $\state$. A policy $\policy$ for a problem class
$\problemclass$ assigns to each task $\task\in\problemclass$ a relation
$\policy(\task)\subseteq\transitions_\task$. It is a relation, not a function: from a
state, $\policy$ may admit several outgoing transitions rather than prescribe a
unique next step.
In our syntax, $\policy$ is given by a finite set of \defined{rules}. A rule
$r=(\mathit{pre},\mathit{eff})$ pairs a set $\mathit{pre}$ of \emph{tests}
with a set $\mathit{eff}$ of \emph{effects}. A test constrains the source state:
for a Boolean feature $b\in\features_{\Boolean}$ it is $b$ or $\neg b$, and for a numerical feature
$n\in\features_{\Numerical}$ it is $n=0$ or $n>0$. An effect constrains how a feature changes from
the source state $\state$ to the target state $\state'$: a Boolean feature must
be true ($b$) or false ($\neg b$) in $\state'$, and a numerical feature must
strictly increase ($\INC{n}$), strictly decrease ($\DEC{n}$), or keep its value
($\REM{n}$).\footnote{Prior rule-based policies define an effect $\UNK{n}$ permitting
arbitrary change and treat features absent from $\mathit{eff}$ as unchanged;
we make arbitrary change the default, so $\mathit{eff}$ lists only constrained features.}
A transition $(\state,\state')$ is \defined{compatible} with a rule $r$ if
every test in $\mathit{pre}$ holds in $\state$ and every effect in $\mathit{eff}$
holds for $(\state,\state')$. The policy selects exactly the compatible
transitions: $\policy(\task)$ contains the edges of $\transitions_\task$ compatible
with at least one rule. Finally, $\policy$ solves $\problemclass$ if, for every
solvable $\task\in\problemclass$, every maximal path from $\initialstate_\task$ in the
policy-induced transition graph is finite and ends in $\goalstatesof{\task}$.

%% file: learning.tex
\section{Counterexample-Guided General Policy Synthesis}
\label{sec:learning}

The generator agent returns only a feature set $\features$ and rules over
it. Four tools evaluate but never modify this policy. \textsc{ExecutePolicy} and
\textsc{ProvePolicy} assess candidates in the refinement loop, and
\textsc{SampleGenerator} and \textsc{ProveSolvability} generate tasks for
counterexample search. Only tasks shown solvable where the current
policy fails join the training set. A failed check returns the task and
concrete failure information for the generator agent to
revise features or rules.

\subsection{Policy Execution and Exhaustive Verification}

\textsc{ExecutePolicy} and \textsc{ProvePolicy} evaluate a policy $\policy$ on
a finite task set $\problemclass'\subseteq\problemclass$. For each
$\task\in\problemclass'$, let
$\policygraph^\policy_\task$ be the full finite reachable graph induced by
$\policy$, and let $\policypaths^\policy_\task$ be its maximal paths from the
initial state. \textsc{ExecutePolicy} produces one execution trace
$\widehat{\policypath}^\policy_\task$ by choosing uniformly at random among
the policy-compatible successors at each encountered branch. Execution stops
at a goal, an unhandled state, or the first repeated state (a cycle). Write $\pathsuccess{\policypath}$ iff $\policypath$ is finite and ends
in a goal. For every task, the success conditions are
\[
\begin{aligned}
\textsc{ExecutePolicy} &:~ \pathsuccess{\widehat{\policypath}^\policy_\task},\\
\textsc{ProvePolicy} &:~ \forall\policypath\in
  \policypaths^\policy_\task:\pathsuccess{\policypath}.
\end{aligned}
\]
Execution is the cheaper first check. A trace that reaches an unhandled state
or closes a non-goal cycle refutes the candidate on that task, whereas a trace
that reaches a goal does not establish that the policy solves the task. Only
candidates for which execution finds no failure are verified exhaustively.
\textsc{ProvePolicy} instead explores the full induced graph. When
\textsc{ProvePolicy} terminates successfully, it proves that the policy solves
that finite task, not the full problem class. A resource limit in either check
neither verifies nor refutes the policy.

An \emph{unhandled state} is a reachable non-goal state with no policy-compatible
successor. For each such state, the generator agent receives the failing
task, a $\policy$-compatible trace to the state, all one-step successors in the
task's transition system, and any plan found by resource-bounded lazy greedy
best-first search with \hFF{}. For a non-goal cycle, it receives a
$\policy$-compatible trace prefix and the cycle itself. At most \nfail{} unhandled
states and one non-goal cycle are returned per task. Our task-only ablation
returns only the failing task.

\subsection{Training-Set Construction}

During synthesis, two tools instantiate task-generator configurations selected
for counterexample search and establish which generated tasks are solvable.
Only solvable tasks on which the current policy fails join the training set.

\paragraph{Tool 3: \textsc{SampleGenerator}.}
Each domain has a task generator
$\taskgenerator\colon\parameterspace\to\problemclass$. A parameter
$\parameter\in\parameterspace$ comprises a configuration---quantities
such as object counts, grid dimensions, or goal probabilities---and, where
applicable, a random seed. Given finite
$\parameterspace'\subseteq\parameterspace$,
\textsc{SampleGenerator} returns the task set
$\taskgenerator(\parameterspace')=\{\taskgenerator(\parameter)\mid\parameter\in\parameterspace'\}\subseteq\problemclass$.
Each round, the adversarial agent
selects configurations and the orchestrator assigns seeds, yielding
$\parameterspace'$ to challenge the current policy. The resulting solvable
tasks are tested against the policy; only failing ones join the
training set. After synthesis, the generator produces a disjoint,
difficulty-scaled held-out test set.

\paragraph{Tool 4: \textsc{ProveSolvability}.}
On a finite task set, \textsc{ProveSolvability} runs resource-bounded lazy
greedy best-first search with \hFF{} on each task and reports the
search status and, if found, plan length and cost. A plan
establishes solvability; failing to find one within the limit does not
show unsolvability. Only tasks with a plan are eligible for
policy testing.

\subsection{The Synthesis Procedure}

Synthesis alternates between counterexample search and policy refinement.
An \emph{orchestrator} coordinates two persistent
language-model agents, transfers their outputs, alone invokes the
symbolic tools, and enforces resource and proposal limits. The
adversarial agent searches for tasks where the policy
fails; the generator agent revises it on the resulting training
set.

\begin{figure}[t]
  \centering
  \includegraphics{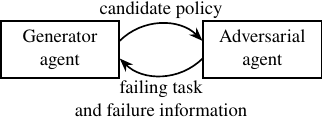}
  \caption{The orchestrator passes a candidate policy from the
  generator agent to the adversarial agent and returns a
  solvable failing task and its failure information.}
  \label{fig:state-machine}
\end{figure}

\paragraph{Counterexample Search.}
Persistent generator and adversarial agent sessions have
fixed, domain-independent roles (Figure~\ref{fig:state-machine}). The empty
policy is first passed to the adversarial agent, which selects
\nbatch{} base task-generator configurations per search round. For seeded
generators, the orchestrator assigns up to \nseed{} seeds per configuration; an
unseeded configuration yields one task. \textsc{SampleGenerator} instantiates
these choices. From each configuration, at most one task that is both shown
solvable within the resource bound and exposes a policy failure enters the
training set. That task and its failure information are passed to the
generator agent for revision.

The orchestrator archives every generated task shown solvable. Each candidate
is rechecked on it; fresh
search begins only if every check ends without failure or resource
exhaustion. Synthesis accepts the policy after \nround{} conclusive rounds find
no failing task. A run allows \ngen{} generator and \nadv{}
adversarial proposals. Held-out tasks never enter synthesis.

\begin{figure}[t]
  \centering
  \includegraphics{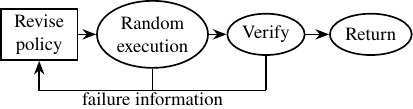}
  \caption{Policy refinement. The generator agent revises the policy;
  the orchestrator performs randomized execution and verifies surviving
  candidates. Failures trigger revision; success returns the
  candidate for counterexample search.}
  \label{fig:generator-refinement}
\end{figure}

\paragraph{Policy Refinement.}
On each generator iteration (Figure~\ref{fig:generator-refinement}), the
generator agent revises the current policy using the training tasks and
returned failure information, together with the policy- and
feature-language prompt inputs reproduced in the supplement. The orchestrator
first performs one randomized policy execution per training task with
\textsc{ExecutePolicy}, allowing the cheaper check to reject a candidate before
exhaustive verification. If the resulting trace does not fail,
\textsc{ProvePolicy} explores the full reachable policy-induced graph of every
training task. A failure from either check returns to the generator
agent. Every revision restarts execution on the entire training set. If
both checks terminate successfully, the
orchestrator returns the candidate for counterexample search.

%% file: experiments.tex
\section{Experiments}
\subsection{Benchmark Domains and Task Generation}

We considered 15 classical planning domains, most of which have appeared in the International Planning Competition, and used PDDL generators \cite{seipp-et-al-zenodo2022} to construct all tasks.
Where available, we follow the corresponding IPC generator's sampling
procedure for initial states and goals; the tasks used for synthesis and in
Table~\ref{tab:generated-test-results} are newly generated rather than official
IPC benchmark tasks.
Hiking-Binary (abbreviated Hiking-Bin.) is an equivalent reformulation of the original Hiking domain where we compiled a ternary relation \textsf{persons}/3 into a single binary relation \textsf{personof}/2 that links each person to a couple. We adopted this reformulation because our grammar does not support ternary relations.
Apart from this reformulation, the generators are unchanged: we supplied a few
example configurations and tuned no parameter ranges. Generator coverage
defines the problem class, so failures outside it cannot be found.

\subsection{Synthesis Setup}

A Python orchestrator coordinated persistent generator and
adversarial Codex agents (GPT-5.6 Sol, maximum reasoning), stored
their outputs, assigned disjoint deterministic seed windows, and invoked the
C++ symbolic tools. The agents inspected only named files and returned policies
or task-generator configurations without seeds. Syntactically invalid policies
received at most five correction attempts in the same session.
\textsc{ExecutePolicy} performed one execution per task, choosing uniformly
among policy-compatible successors; \textsc{ProvePolicy} returned at most
$\nfail=1$ unhandled state per task. At most one failing task per configuration
was added to the training set. We set $\ngen=10$, $\nadv=50$, $\nbatch=3$,
$\nseed=30$, and $\nround=3$.
Pilot runs found that $\nbatch=1$ required more generator iterations and
$\nseed=1$ accepted policies that later failed on tasks found by a broader
search over seeds, motivating $\nbatch=3$ configurations
and $\nseed=30$ seeds per configuration.
Each call to \textsc{ExecutePolicy}, \textsc{ProvePolicy}, and
\textsc{ProveSolvability} was limited to $10^6$ generated states and 60 seconds
per task. A counterexample-search round was conclusive only if each of its
\nbatch{} task-generator configurations yielded at least one task shown
solvable within these bounds and all generated tasks passed randomized
execution and exhaustive verification. Resource-limited rounds neither
established a policy failure nor counted toward the stopping condition and were reported inconclusive. Prompt templates, objectives, and limits were
domain-independent; only the PDDL domain and task generator were
domain-specific.

\subsection{Synthesis Results}

\begin{table*}[t]
\small
\centering
\tabcolsep=2.25pt
\input{table-learning.tex}
\caption{Final learned policies and synthesis outcomes with detailed failure
information (left: a failing trace and, as applicable, the unhandled state with
its immediate successors or the non-goal cycle) and failing-task-only feedback
(right); task generation, the stopping condition, and resource limits are
identical.
$\text{GEN}$ and $\text{ADV}$ are generator iterations and
adversarial-search rounds; $\text{T}_{\text{LM}}$ and
$\text{T}_{\text{tools}}$ are language-model and tool wall-clock
times, rounded to seconds. $\text{B}$ and $\text{N}$ are
the Boolean and numerical feature counts, $\text{C}_{\text{m}}$ and
$\text{C}_{\text{s}}$ their maximum and summed complexity, and $\text{R}$
the rule count. \colPv{}
and \colEx{} report final verification and execution on the distinct training
and counterexample-search tasks checked against the returned policy, not a
separate data split:
$x$ abbreviates $x/x$, unequal counts remain $x/y$, and $^{+r}$ gives additional
resource-limited tasks. The left Driverlog
row is one of the $3/5$ matched trials below that led to a policy with no
observed failure; $^\dagger$ on $\text{GEN}$ marks ablation runs that reached the
ten-proposal generator limit without acceptance, where verification was not
run because execution found a counterexample.}
\label{tab:results}
\end{table*}

Table~\ref{tab:results} reports one run per domain and feedback condition.
Beyond the matched repetitions for Driverlog and Floortile below, evidence is
informal: in development, repeated runs behaved consistently, and renamed
domains still succeeded but sometimes needed more rounds.
In the main detailed-failure-information configuration, 11 of the 15
reported runs met the bounded counterexample-search stopping condition
within six generator iterations and six adversarial-search rounds.
The remaining four runs did not meet the stopping condition because of a
resource limit: exhaustive verification reached its limit on four Floortile tasks,
five Gripper tasks, and one Hiking-Binary task, and in Grid one of the three search configurations
yielded no task shown solvable, although the policy passed execution and
verification on all 467 checked tasks. Each run returned its last policy, which passed every check that terminated; beyond these checks, it is
evaluated only empirically. One generator iteration
sufficed in ten runs;
Barman, Childsnack, and Hiking-Binary required two, Floortile four, and
Driverlog six.
Language-model time per run ranges from 513 to 4,374 seconds; together, the 15
runs used 17.0M input tokens (14.5M cached) and 0.7M output
tokens.

We ran no pool-based learner; published results show where they
stand. D2L bounds feature complexity by 8--9 and omits role composition
\cite{frances-et-al-aaai2021}; it learned policies for Delivery, Miconic, and
Gripper, consistent with their low iteration counts. At that bound, the ASP-based learner of \inlinecite{drexler-et-al-icaps2022}
exhausted its resources on Childsnack, Delivery, and Miconic.
With bounds of 15--20 and up to 260K features, \inlinecite{bonet-geffner-kr2025}
find no policy for one-cocktail Barman, Driverlog, Hiking, Logistics, and
Satellite, mostly as the pool lacks a needed feature; their Blocks-4
policy needs search on larger tasks, and their Childsnack policy solves 42\% of
them. Six of our policies use features of complexity 26--173.
To our knowledge, Barman, Blocks-4, Driverlog, Floortile, Hiking-Binary,
Logistics, and Satellite have no prior learned policies in this language, apart
from that Blocks-4 policy.

The policies learned with detailed failure information have 2--24 rules, but
Barman, Driverlog, Floortile, Grid, Hiking-Binary, and Logistics have cumulative
feature complexity above 100. Prior work manually specified similarly rich
features for policy sketches \cite{drexler-et-al-jair2024} and generalized
potential heuristics \cite{frances-et-al-ijcai2019}, but complexity values are
not comparable across grammars.

With detailed failure information, execution succeeds on every task in the
final checks, and exhaustive verification shows that each policy solves
every task where it terminates.

\subsection{Contribution of Adaptive Counterexample Search}

The main-configuration runs in Table~\ref{tab:results} support a post-hoc
comparison based on the intermediate policies recorded during synthesis; this
is not a separately executed ablation. Every policy passed execution and
exhaustive verification on the current training set before counterexample
search. Without further counterexample search, the first such policy would have
been returned. In Barman, Childsnack, Driverlog, Floortile, and Hiking-Binary,
a later solvable task showed that such a policy failed. The first
counterexample-search round initializes the training set rather than following
a verified-policy failure; each later round follows one. Their
numbers of adversarial-search rounds, $(2,2,6,4,2)$, therefore
contribute $1+1+5+3+1=11$ post-verification
counterexamples.

These counterexamples demonstrate that verification on the current training
set was insufficient in 5 of the 15 runs. On the held-out tasks, the first
verified policies of these five domains execute successfully on only 70, 60,
43, 52, and 20 of 100 tasks, respectively ($245/500$, versus $500/500$ for the
final policies); every miss is an unhandled state or a cycle.

To separate the adversarial agent's choice of configurations from the
loop itself, we compared, from the logs, its configurations
against verified policies with random ones from the same
parameter range. Of 21 freshly proposed adversary configurations, 13 (62\%)
exposed a failure, versus 82 of 210 random ones (39\%); all adversary tasks
were solvable, versus 84\% of random ones. Random configurations in the
same loop thus also expose failures; the agent finds them more
often. A budget-matched fixed set was not compared.

\subsection{Effect of Detailed Failure Information}

In the main configuration, each counterexample supplies the failing task and
the detailed failure information described above. The failing-task-only ablation
tests whether this feedback improves synthesis by returning only the
failing task; all other settings remain unchanged (right block of
Table~\ref{tab:results}).

Detailed failure information matters where revision is hard. Ten
main-configuration runs needed one generator iteration, so no proposed policy
was revised, and the context does not uniformly reduce generator
iterations or language-model time. Its clearest benefit is on
Driverlog, which required the most revisions. In five matched trials per condition, it led to a policy with
no observed failure in $3/5$ Driverlog runs, versus $0/5$ with
failing-task-only feedback. All three policies executed successfully on every held-out Driverlog task. Floortile yielded policies with no observed failure in $5/5$
detailed-feedback runs (3 accepted, 2 resource-limited), versus
$4/5$ accepted failing-task-only runs; all nine executed successfully on the
held-out tasks.

\subsection{Test Evaluation}

After synthesis, we evaluated each policy by greedy execution, producing one
trace on each of 100 generated held-out tasks per domain.
We ran this evaluation with the Lab toolkit \cite{seipp-et-al-zenodo2017}. All evaluation runs used an 8~GB memory limit and a 30-minute timeout.
As reference points, we also ran two established satisficing domain-independent
planners, \lama \cite{richter-westphal-jair2010} and Dual-\bfws
\cite{lipovetzky-geffner-aaai2017}, on the same generated tasks.

The held-out tasks are substantially larger than those in the final
training sets and, in several domains, than every configuration explored
during synthesis. Blocks-4 has 2--4 blocks in the training set,
counterexample search generated up to 24, and the held-out
tasks contain 25--124.
For Gripper, the ranges are 1--3, up to 21, and 22--121 balls.
Driverlog's training set reaches 5 locations, 2 drivers, 2 trucks, and 1
package, while one
held-out task contains 18, 13, 12, and 12. The policies
execute successfully on all 1,500 generated test tasks. One successful trace
does not show that a policy solves the task: every maximal path must reach a
goal.

For tasks we did not generate, we ran the final policies,
under the same limits, on the IPC 2023 learning-track test sets of the six
shared domains: 461 of 540 executions succeeded, including all 360 on easy
and medium tasks and 101 of 180 on hard ones. The other 79 hit resource
limits; none failed.

T in Table~\ref{tab:generated-test-results} is wall-clock time and includes
launching each method's container, which takes 0.3--0.4 seconds for the
planners and 0.66 seconds for the policy executor. Overall, the policy (1.29
seconds) lies between \lama{} (1.12) and Dual-\bfws{} (1.61). Without launch,
the policy takes 0.35 seconds and \lama{} 0.53; the Dual-\bfws{} logs do not
separate it.

\begin{table}[t]
\small
\centering
\tabcolsep=3pt
\input{table-testing.tex}
\caption{Generated test tasks; the policy is executed
greedily, once per task. S counts tasks with a plan found (planners) or a
goal-reaching execution (policy). T is the per-domain geometric mean of
wall-clock runtime (s) over tasks counted for all three methods; policy time
excludes synthesis. Total: geometric mean over domains.}
\label{tab:generated-test-results}
\end{table}

\subsection{Analysis}

We inspect four domains in more detail and relate the learned policies to previous results and analyses from the literature.

\paragraph{Delivery.}

\newcommand{\deliveryr}{r}
\newcommand{\deliveryc}{c}
\newcommand{\deliverydp}{d_p}
\newcommand{\deliverydg}{d_g}

In Delivery, a single truck delivers packages to target locations in a grid.
The policy repeatedly approaches an undelivered package, picks it up, approaches its goal, and delivers it.
The features $\features_D=\{\deliveryr,\deliveryc,\deliverydp,\deliverydg\}$ count undelivered packages ($\deliveryr$), test whether the truck carries a package ($\deliveryc$), and measure the truck's distance to an undelivered package ($\deliverydp$) and to the carried package's goal ($\deliverydg$).
The rules are:
\begin{center}
\begin{tabular}{ll}
$\prule{\EQ{\deliveryc},\GT{\deliverydp}}{\DEC{\deliverydp},\REM{\deliveryr}}$ & ; go to package \\
$\prule{\EQ{\deliveryc},\EQ{\deliverydp}}{\INC{\deliveryc},\REM{\deliveryr}}$ & ; pick it up \\
$\prule{\GT{\deliveryc},\GT{\deliverydg}}{\DEC{\deliverydg},\REM{\deliveryc},\REM{\deliveryr}}$ & ; go to target \\
$\prule{\GT{\deliveryc},\EQ{\deliverydg}}{\DEC{\deliveryc},\DEC{\deliveryr}}$ & ; deliver package \\
\end{tabular}
\end{center}
Unlike the restricted Delivery fragment considered by
\inlinecite{frances-et-al-aaai2021}, in which the package target location is
fixed, our tasks vary that location.
The key feature $\deliverydg$ binds navigation to the carried package's own target.

\paragraph{Logistics.}
In Logistics, packages move within cities by truck and between cities by plane. The policy uses trucks for same-city deliveries, routes others through airports, and delivers by truck in the destination city.
It uses role composition to recognize whether packages and vehicles are in the
package's destination city---a relation also found important by
\inlinecite{stahlberg-et-al-kr2023} but often excluded from bounded enumeration
for its cost \cite{frances-et-al-aaai2021}.

\paragraph{Driverlog.}
In Driverlog, trucks carry packages but require drivers, and packages, trucks,
and drivers may all have goals. The policy delivers packages first, then
satisfies driver goals while retaining one usable driver until the
truck goals are complete. It uses $\textsf{driving}(d,t)$ to bind an active
driver--truck pair, preventing aggregate distance features from switching
between objects. This addresses the set-distance aliasing previously
handled with summed per-driver distances \cite{drexler-et-al-jair2024};
indexical policies could express the binding more directly
\cite{bonet-et-al-neurips2023wsgenplan}.

\paragraph{Hiking-Binary.}
Hiking-Binary requires each couple and a tent to advance together along a trail,
with cars used to move people and equipment into position. The policy stages
these resources before advancing a couple, preserving what is needed for
subsequent moves. It uses qualified number restrictions to detect, for example,
whether both partners are co-located and whether enough cars are available
nearby, making exhaustive feature enumeration impractical.

%% file: table-learning.tex
\begin{tabular}{@{}l*{11}{r}@{\hspace{5pt}}*{11}{r}@{}}
\toprule
& \multicolumn{11}{c}{Detailed Failure Information}
& \multicolumn{11}{c}{Failing Task Only} \\
\cmidrule(lr){2-12}\cmidrule(l){13-23}
& \multicolumn{4}{c}{Synthesis} & \multicolumn{5}{c}{Policy} & \multicolumn{2}{c}{Final Checks}
& \multicolumn{4}{c}{Synthesis} & \multicolumn{5}{c}{Policy} & \multicolumn{2}{c}{Final Checks} \\
\cmidrule(lr){2-5}\cmidrule(lr){6-10}\cmidrule(lr){11-12}
\cmidrule(lr){13-16}\cmidrule(lr){17-21}\cmidrule(l){22-23}
\colDomain
& \colG & \colA & \colTag & \colTnon & \colFB & \colFN & \colCmax & \colCsum & \colR & \colPv & \colEx
& \colG & \colA & \colTag & \colTnon & \colFB & \colFN & \colCmax & \colCsum & \colR & \colPv & \colEx \\
\midrule
Barman       & 2 & 2 & 2113 & 668 & 0 & 15 & 76 & 335 & 17 & 253 & 253 & 3 & 1 & 2471 & 317 & 13 & 3 & 45 & 215 & 16 & 213 & 213 \\
Blocks-3     & 1 & 1 & 681 & 366 & 1 & 1 & 12 & 14 & 2 & 335 & 335 & 1 & 1 & 809 & 404 & 0 & 1 & 14 & 14 & 1 & 335 & 335 \\
Blocks-4     & 1 & 1 & 893 & 307 & 2 & 2 & 13 & 31 & 4 & 335 & 335 & 1 & 1 & 945 & 3913 & 1 & 3 & 17 & 40 & 4 & $387^{+38}$ & 425 \\
Childsnack   & 2 & 2 & 1213 & 158 & 6 & 2 & 17 & 66 & 8 & 243 & 243 & 1 & 1 & 1051 & 123 & 0 & 8 & 16 & 56 & 10 & 226 & 226 \\
Delivery     & 1 & 1 & 694 & 150 & 0 & 4 & 16 & 40 & 4 & 354 & 354 & 1 & 1 & 646 & 148 & 0 & 4 & 16 & 39 & 4 & 354 & 354 \\
Driverlog    & 6 & 6 & 4374 & 324 & 0 & 17 & 38 & 333 & 24 & 474 & 474 & $10^{\dagger}$ & 7 & 3965 & 114 & 1 & 15 & 36 & 294 & 22 & -- & 56/59 \\
Ferry        & 1 & 1 & 665 & 120 & 1 & 2 & 9 & 16 & 4 & 298 & 298 & 1 & 1 & 528 & 85 & 2 & 2 & 11 & 23 & 4 & 251 & 251 \\
Floortile    & 4 & 4 & 3174 & 1361 & 1 & 6 & 173 & 396 & 6 & $255^{+4}$ & 259 & $10^{\dagger}$ & 5 & 5078 & 275 & 4 & 5 & 55 & 292 & 4 & -- & 178/179 \\
Goldminer    & 1 & 1 & 1734 & 242 & 3 & 4 & 9 & 33 & 6 & 337 & 337 & 3 & 1 & 1750 & 166 & 3 & 6 & 13 & 57 & 10 & 335 & 335 \\
Grid         & 1 & 1 & 1565 & 227 & 2 & 6 & 26 & 105 & 8 & 467 & 467 & 1 & 1 & 994 & 161 & 3 & 6 & 26 & 114 & 10 & 341 & 341 \\
Gripper      & 1 & 1 & 854 & 347 & 1 & 2 & 4 & 10 & 4 & $7^{+5}$ & 12 & 1 & 1 & 361 & 271 & 1 & 1 & 4 & 6 & 4 & $8^{+4}$ & 12 \\
Hiking-Bin.  & 2 & 2 & 2019 & 498 & 8 & 3 & 51 & 345 & 10 & $59^{+1}$ & 60 & 2 & 2 & 2493 & 2767 & 5 & 9 & 15 & 135 & 12 & $86^{+12}$ & 98 \\
Logistics    & 1 & 1 & 1581 & 149 & 0 & 6 & 32 & 106 & 8 & 318 & 318 & 1 & 1 & 1676 & 636 & 1 & 2 & 55 & 119 & 4 & $315^{+2}$ & 317 \\
Miconic      & 1 & 1 & 513 & 52 & 0 & 2 & 17 & 21 & 3 & 137 & 137 & 1 & 1 & 461 & 70 & 0 & 3 & 15 & 19 & 3 & 190 & 190 \\
Satellite    & 1 & 1 & 1218 & 105 & 4 & 3 & 15 & 52 & 7 & 211 & 211 & 1 & 1 & 813 & 107 & 4 & 3 & 23 & 85 & 7 & 199 & 199 \\
\bottomrule
\end{tabular}

%% file: table-testing.tex
\begin{tabular}{lcccccc}
\toprule
\multirow{2}{*}{Domain} & \multicolumn{2}{c}{\lama} & \multicolumn{2}{c}{\bfws} & \multicolumn{2}{c}{Policy}\\
\cmidrule(lr){2-3}\cmidrule(lr){4-5}\cmidrule(l){6-7}
 & S & T & S & T & S & T\\
\midrule
Barman      \numtasks{100} & 93 & 2.18 & 99 & 14.60 & \textbf{100} & 1.25 \\
Blocks-3    \numtasks{100} & \textbf{100} & 1.22 & \textbf{100} & 2.18 & \textbf{100} & 0.83 \\
Blocks-4    \numtasks{100} & \textbf{100} & 4.15 & 81 & 24.17 & \textbf{100} & 2.04 \\
Childsnack  \numtasks{100} & 74 & 1.13 & 76 & 2.33 & \textbf{100} & 3.45 \\
Delivery    \numtasks{100} & \textbf{100} & 0.58 & \textbf{100} & 0.46 & \textbf{100} & 0.78 \\
Driverlog   \numtasks{100} & \textbf{100} & 1.21 & \textbf{100} & 0.65 & \textbf{100} & 1.31 \\
Ferry       \numtasks{100} & \textbf{100} & 0.51 & 97 & 0.40 & \textbf{100} & 0.76 \\
Floortile   \numtasks{100} & 40 & 2.60 & 32 & 2.90 & \textbf{100} & 0.86 \\
Goldminer   \numtasks{100} & 84 & 0.67 & \textbf{100} & 0.56 & \textbf{100} & 0.89 \\
Grid        \numtasks{100} & \textbf{100} & 0.58 & \textbf{100} & 0.46 & \textbf{100} & 0.80 \\
Gripper     \numtasks{100} & \textbf{100} & 0.62 & \textbf{100} & 0.84 & \textbf{100} & 1.42 \\
Hiking-Bin. \numtasks{100} & 94 & 10.62 & 52 & 74.62 & \textbf{100} & 11.01 \\
Logistics   \numtasks{100} & \textbf{100} & 0.64 & \textbf{100} & 0.70 & \textbf{100} & 1.29 \\
Miconic     \numtasks{100} & \textbf{100} & 0.50 & \textbf{100} & 0.39 & \textbf{100} & 0.76 \\
Satellite   \numtasks{100} & 99 & 0.56 & \textbf{100} & 0.48 & \textbf{100} & 0.88 \\
\midrule
Total       \numtasks{1500} & 1384 & 1.12 & 1337 & 1.61 & \textbf{1500} & 1.29 \\
\bottomrule
\end{tabular}

%% file: conclusions.tex
\section{Conclusions}

Feature-based generalized planning faces two bottlenecks. 
First, prior approaches construct a finite feature pool by breadth-first enumeration in order of feature complexity. 
Because the number of candidate features grows exponentially with complexity, practical enumeration reaches only a bounded depth: a necessary feature of sufficiently high complexity is never generated and therefore cannot be selected. 
Second, synthesis relies on a training set constructed in advance to expose all situations relevant to a correct policy.

Our method sidesteps both bottlenecks. 
The generator agent constructs features on demand and proposes a complex feature directly, without first enumerating every lower-complexity candidate. 
Similarly, the adversarial agent starts without training tasks and searches for solvable tasks that break the policy; confirmed failures form the training set.

The results support both.
On-demand feature generation yields a policy with a feature of complexity 173; an equivalent expression may be shorter but still beyond practical breadth-first enumeration.
From an empty training set, counterexample search finds 11 solvable failures in five domains after the policy passed its training set.
The final policies execute successfully on all 1,500 larger held-out tasks.

These experiments do not prove correctness over an unbounded problem class: exhaustive verification covers only finite tasks, and bounded counterexample search provides a stopping condition, not a proof. 
Proofs over parameterized task families remain future work. 
The experiments also use a single language model and compare the adversarial agent with random selection only post hoc.
Nevertheless, the results show that failures can drive focused, on-demand feature construction, training-task selection, and policy repair.

%% file: acknowledgements.tex
\section{Acknowledgements}

This work was supported by the Swedish Foundation for Strategic Research and the Wallenberg AI, Autonomous Systems and Software Program (WASP) funded by the Knut and Alice Wallenberg Foundation. Computational resources were provided by the National Academic Infrastructure for Supercomputing in Sweden (NAISS), funded by the Swedish Research Council.
The research has been supported by the Alexander von Humboldt Foundation with funds from the Federal Ministry for Education and Research, Germany. This project was also funded by the German Federal Ministry of Education and Research (BMBF) and the Ministry of Culture and Science of the German State of North Rhine-Westphalia (MKW) under the Excellence Strategy of the Federal Government and the L\"{a}nder.